\documentclass[final,3p,times,twocolumn]{elsarticle}

\usepackage{epsfig}

\usepackage{graphicx}%
\usepackage{multirow}%
\usepackage{amsmath,amssymb,amsfonts}%
\usepackage{amsthm}%
\usepackage{mathrsfs}%
\usepackage[title]{appendix}%
\usepackage{textcomp}%
\usepackage{manyfoot}%
\usepackage{booktabs}%
\usepackage{algorithmicx}%
\usepackage{algpseudocode}%
\usepackage{listings}%
\usepackage[ruled,vlined]{algorithm2e}
\usepackage{color, colortbl}
\usepackage{siunitx}

\usepackage{booktabs}
\usepackage{multirow}
\usepackage[table,xcdraw]{xcolor}
\usepackage{times,epsf,mathtools,xcolor,amssymb,amsmath,hyperref, enumitem,wrapfig, subcaption, comment, cleveref, appendix, float}
\usepackage{tabu}
\usepackage{xcolor}
\usepackage{graphicx}
\usepackage{tikz}
\usetikzlibrary{shapes.geometric, arrows}

\definecolor{LightCyan}{rgb}{0.88,1,1}

\begin{document}

\begin{frontmatter}


 \ead{ahmedf9@erau.edu}


\title{ ViT-TDA: Topology-Aware Token Fusion in Vision Transformers for Retinal Disease Classification}


\author[aff1]{Faisal Ahmed}

\address[aff1]{Department of Data Science and Mathematics, Embry-Riddle Aeronautical University, 3700 Willow Creek Rd, Prescott, Arizona 86301, USA}

\begin{abstract}
Retinal diseases such as diabetic retinopathy (DR) and age-related macular degeneration (AMD) are major causes of visual impairment, highlighting the need for accurate and reliable automated diagnostic systems. Although Vision Transformers (ViTs) have demonstrated strong capabilities in capturing global image representations, they may not fully exploit the complementary structural information encoded by topological descriptors. To address this limitation, this paper proposes a topology-aware Vision Transformer framework, termed ViT-TDA, that integrates topological data analysis (TDA) features into the transformer architecture through token-level fusion. Specifically, the standardized TDA feature vector is partitioned into eight segments, each of which is projected into a 768-dimensional token representation and augmented with positional embeddings. These topological tokens are jointly processed with the complete set of 197 ViT tokens, including the class token and patch tokens, through a transformer encoder, enabling cross-modal interactions between image-based and topological representations. To enhance classification robustness and preserve complementary information, the final prediction is obtained by combining the fused class token, the original ViT class token, and the average representation of the TDA tokens. Furthermore, gradient clipping and differential learning rates are employed to stabilize training and mitigate optimization collapse. The proposed framework is evaluated on the APTOS 2019 dataset for binary and five-class diabetic retinopathy classification, as well as the IChallenge-AMD dataset for binary AMD classification. Experimental results demonstrate that ViT-TDA achieves accuracies of 99.18\%, 88.28\%, and 94.25\%, respectively, with corresponding AUC scores of 99.52\%, 94.61\%, and 95.78\%. Ablation studies demonstrate consistent improvements over the standalone ViT baseline, while comparative evaluations show competitive performance against existing approaches. These results indicate that integrating topological descriptors through token-level fusion can enhance transformer-based retinal image classification by leveraging complementary visual and structural representations.

\end{abstract}


\begin{highlights}

    \item We propose ViT-TDA, a topology-aware Vision Transformer framework that integrates topological descriptors into deep visual representation learning for retinal disease classification.

    \item We introduce a token-level fusion strategy in which TDA descriptors are transformed into eight learnable tokens in the 768-dimensional embedding space and jointly processed with the ViT image tokens through transformer-based self-attention. This enables explicit interaction between structural topological information and global visual representations.

    \item We develop a complementary classification strategy that combines the fused classification token, the original ViT classification token, and the aggregated TDA token representation, thereby preserving both visual and topological information in the final prediction.

    \item We evaluate the proposed framework on three retinal disease classification settings: binary DR classification and five-class DR classification using the APTOS dataset, and AMD classification using the IChallenge-AMD dataset. The experimental results demonstrate promising performance, with accuracies of $99.18\%$, $88.28\%$, and $94.25\%$, respectively.

    \item We conduct an ablation study to investigate the contribution of TDA-based representations and their integration with ViT, demonstrating the effectiveness of incorporating topological information into transformer-based retinal image classification.

\end{highlights}


\end{frontmatter}




\section{Introduction}
\label{sec:introduction}

Retinal diseases, including diabetic retinopathy (DR) and age-related macular degeneration (AMD), are among the major causes of vision impairment and blindness worldwide. According to the World Health Organization (WHO), approximately 2.2 billion people experience near or distance vision impairment, with at least 1 billion cases being preventable or yet to be addressed~\cite{WHO2023vision}. The growing prevalence of these conditions highlights the importance of early detection, accurate diagnosis, and timely intervention to prevent irreversible vision loss. However, retinal disease assessment frequently depends on the manual examination of fundus images by trained ophthalmologists. This process can be time-consuming, requires specialized expertise, and may limit access to timely screening, particularly in resource-constrained healthcare settings. Consequently, developing reliable automated methods for retinal disease classification has become an important research objective.

Recent advances in machine learning (ML) and deep learning (DL) have demonstrated considerable potential for automated retinal disease assessment. Beyond disease classification, learning-based approaches have been investigated for predicting disease progression using retinal imaging~\cite{silva2024automated}. The integration of clinical information with imaging modalities, such as optical coherence tomography angiography (OCT-A), has also been explored to improve DR classification~\cite{dow2023deep}. Despite these developments, accurately classifying retinal diseases remains challenging because diagnostic information can involve subtle lesions, variations in retinal appearance, and complex structural patterns distributed across different image regions. In particular, relying exclusively on visual appearance may not fully capture the underlying structural organization of retinal abnormalities. This motivates the development of classification frameworks that can combine complementary visual and structural information.

Vision Transformers (ViTs) offer a promising foundation for addressing this challenge because their self-attention mechanism enables the modeling of relationships between spatially distant image regions~\cite{dosovitskiy2020image}. However, although ViTs can learn rich visual representations, they do not explicitly encode topological properties, such as connectivity and structural organization, that may provide additional information for distinguishing retinal disease patterns. Topological Data Analysis (TDA), particularly through persistent homology, provides a mathematical framework for characterizing such structural properties across multiple scales. Previous investigations have demonstrated the potential of TDA for analyzing complex medical and biological data, including retinal and histopathological images~\cite{qaiser2019fast,lawson2019persistent, yadav2023histopathological,berry2020functional,crawford2020predicting,ahmed2023topo,ahmed2023topological,ahmed2023tofi,ahmed20253d,ahmed2025topo,ahmed2025robust,ahmed2026four,ahmed2026topological}. Nevertheless, effectively integrating topological descriptors with transformer-based visual representations remains an open research direction. In particular, conventional feature concatenation does not explicitly enable the two representations to interact through attention during feature learning.

To address this limitation, we propose \textit{ViT-TDA: Topology-Aware Vision Transformer with Token-Level Fusion}, a framework that integrates topological information directly into the transformer representation-learning process. Rather than treating TDA descriptors as an independent feature vector or simply concatenating them with visual features, our approach transforms the topological representation into a sequence of learnable tokens. Specifically, the standardized TDA feature vector is divided into eight chunks, which are individually projected into a 768-dimensional embedding space and assigned positional embeddings. These eight TDA tokens are then combined with the original ViT sequence, consisting of one classification token and 196 image patch tokens. The resulting sequence is jointly processed by a transformer encoder, allowing visual and topological tokens to exchange information through self-attention. Furthermore, the classification module combines the fused classification representation, the original ViT classification token, and the mean representation of the TDA tokens. This complementary classification strategy preserves information from both modalities and provides an additional pathway for integrating structural and visual features.

The principal contributions of this work are summarized as follows:

\begin{itemize}
    \item We propose ViT-TDA, a topology-aware Vision Transformer framework that integrates topological descriptors into deep visual representation learning for retinal disease classification.

    \item We introduce a token-level fusion strategy in which TDA descriptors are transformed into eight learnable tokens in the 768-dimensional embedding space and jointly processed with the ViT image tokens through transformer-based self-attention. This enables explicit interaction between structural topological information and global visual representations.

    \item We develop a complementary classification strategy that combines the fused classification token, the original ViT classification token, and the aggregated TDA token representation, thereby preserving both visual and topological information in the final prediction.

    \item We evaluate the proposed framework on three retinal disease classification settings: binary DR classification and five-class DR classification using the APTOS dataset, and AMD classification using the IChallenge-AMD dataset. The experimental results demonstrate promising performance, with accuracies of $99.18\%$, $88.28\%$, and $94.25\%$, respectively.

    \item We conduct an ablation study to investigate the contribution of TDA-based representations and their integration with ViT, demonstrating the effectiveness of incorporating topological information into transformer-based retinal image classification.
\end{itemize}

\section{Related Work}
\label{sec:related}

\subsection{Machine Learning and Deep Learning in Medical Image Analysis}

Machine learning (ML) has been extensively investigated over the past decade as a fundamental approach to medical image analysis, enabling automated disease diagnosis, classification, and interpretation~\cite{singh2020explainable,fourcade2019deep}. In retinal imaging, ML-based techniques have demonstrated considerable potential for improving the accuracy and efficiency of disease assessment~\cite{ting2019artificial}. The major applications of ML in retinal image analysis can be broadly categorized into disease diagnosis and grading, typically formulated as image classification tasks~\cite{pratt2016convolutional}, and lesion detection and segmentation~\cite{li2021applications}. Among these, automated classification and grading of retinal diseases remain important research directions, particularly for diabetic retinopathy (DR) and age-related macular degeneration (AMD).

The advancement of deep learning (DL), particularly convolutional neural networks (CNNs), has substantially improved the performance of automated medical image classification. CNN-based methods can learn hierarchical representations directly from image data, reducing the reliance on manually engineered features. Their effectiveness in retinal image analysis has been demonstrated across a variety of diagnostic tasks~\cite{ting2019deep,orlando2018ensemble}. Comprehensive reviews have further examined the applications of DL in ophthalmology and retinal disease diagnosis~\cite{you2022application,srivastava2023artificial,sarhan2020machine,li2021applications}. In addition to image-based classification, recent studies have investigated advanced ML approaches for disease progression prediction~\cite{silva2024automated} and the integration of clinical information with imaging modalities such as optical coherence tomography angiography (OCT-A) for improved DR classification~\cite{dow2023deep}. Further reviews have explored predictive modeling, glaucoma detection, and emerging DL applications in ophthalmology~\cite{koseoglu2023predictive,ashtari2024glaucoma,nguyen2025deep}.

\subsection{Vision Transformers in Medical Image Analysis}

The introduction of the Vision Transformer (ViT) established the effectiveness of transformer architectures for visual representation learning by dividing images into a sequence of patches and modeling their relationships using self-attention~\cite{dosovitskiy2020image}. In contrast to CNNs, which primarily capture spatial information through local convolutional operations, ViTs can model long-range dependencies and interactions between spatially distant image regions. This capability is particularly valuable in medical imaging, where diagnostic patterns may be distributed across different regions of an image. Furthermore, Data-efficient Image Transformers (DeiT) demonstrated that transformer-based models can be trained effectively under relatively constrained data conditions~\cite{touvron2021training}.

Transformers have subsequently been adopted in a wide range of medical image analysis applications, including classification, segmentation, and multimodal learning~\cite{chen2021transunet,rao2021global,wang2022transformer}. Their ability to capture global contextual information has attracted particular interest in computational histopathology, where diagnostic evidence may be distributed across cellular, glandular, and tissue-level structures. Recent studies and comprehensive surveys have highlighted the growing significance of vision transformers in histopathological image analysis~\cite{attallah2023vision,zhao2023recent,zhou2024comprehensive,xu2023vision}.

The emergence of pathology-specific foundation models has further demonstrated the potential of transformer-based architectures for learning generalizable medical image representations. UNI introduced a general-purpose pathology foundation model trained to learn transferable representations from large-scale histopathology data~\cite{chen2024towards}. CONCH extended this direction through vision-language pretraining for computational pathology~\cite{lu2024visual}, while Virchow demonstrated the effectiveness of large-scale self-supervised learning for general-purpose pathology representation learning~\cite{vorontsov2024foundation}. These models illustrate the ability of transformer architectures to learn rich semantic representations across diverse tissue types and diagnostic tasks.

Recent studies have also explored transfer learning, transformer architectures, and alternative visual representation strategies for medical and histopathological image analysis~\cite{ahmed2026abd,ahmed2025colormap,ahmed2026hog,ahmed2025ocuvit,ahmed2025histovit,ahmed2025repvit,ahmed2026pseudocolorvit,rawat2025efficient,ahmed2025transfer,ahmed2026bridging,ahmed2026enhancing}. Collectively, these investigations demonstrate the increasing effectiveness of transformer-based approaches for medical image classification. However, most existing methods primarily rely on visual appearance and semantic representations learned from image data, without explicitly incorporating topological descriptors that characterize structural organization.

\subsection{Topological Data Analysis in Medical Imaging}

Topological Data Analysis (TDA) has emerged as a complementary mathematical framework for extracting structural information from complex data. In medical image analysis, TDA has gained increasing attention for its ability to characterize geometric and topological properties that may not be fully captured by conventional feature extraction or deep learning representations~\cite{ahmed2026four,ahmed2025topo,ahmed2023topo,ahmed2023topological,ahmed2023tofi,ahmed20253d,yadav2023histopathological,ahmed2025robust,ahmed2026topological,ahmed2026brain,ahmed2026hybrid}. Its applications span diverse domains, including image analysis, neurology, cardiology, hepatology, gene-level and single-cell transcriptomics, drug discovery, evolutionary biology, and protein structure analysis. By identifying persistent structural patterns across different scales, TDA provides a means of characterizing complex data and supporting tasks such as image segmentation, object recognition, registration, and reconstruction.

Persistent homology (PH), one of the principal techniques in TDA, is particularly useful for analyzing the structural organization of medical images. Previous studies have applied PH to histopathological image analysis~\cite{qaiser2019fast,lawson2019persistent, yadav2023histopathological}, fibrin network characterization~\cite{berry2020functional}, and tumor classification~\cite{crawford2020predicting,yadav2023histopathological}. TDA has also been investigated for chest X-ray screening~\cite{ahmed2023topo}, neuronal morphology analysis~\cite{kanari2018topological}, brain artery mapping~\cite{bendich2016persistent}, functional magnetic resonance imaging (fMRI) analysis~\cite{rieck2020uncovering,stolz2021topological}, and genomic inference~\cite{camara2016inference}. These applications demonstrate the potential of topological descriptors to capture structural characteristics relevant to medical diagnosis and biological interpretation.

In retinal imaging, TDA-based methods have been explored for disease characterization and classification, indicating that topological information can provide complementary insights into retinal structures~\cite{ahmed2026four,ahmed2025topo,ahmed2023topo,ahmed2023topological,ahmed2023tofi,ahmed20253d,ahmed2025robust,ahmed2026topological}. Nevertheless, the integration of TDA with deep neural architectures remains an important research direction, particularly in terms of developing effective mechanisms for combining topological descriptors with learned visual representations.

\subsection{Research Gap and Motivation}

Although CNNs and ViTs have achieved substantial progress in medical image classification, their learned representations are primarily driven by visual appearance, texture, and semantic context. While these representations can capture complex image patterns, they may not explicitly encode the topological organization of anatomical structures. Conversely, TDA provides a principled way to characterize structural properties, but standalone topological representations may not capture the rich semantic and visual information learned by deep neural networks.

This motivates the development of a unified framework that combines the complementary strengths of transformer-based visual representation learning and topological feature analysis. In contrast to approaches that use TDA descriptors independently or integrate them through conventional feature concatenation, the proposed ViT-TDA framework introduces topological information as a set of learnable tokens. These tokens are jointly processed with the image tokens through a transformer encoder, enabling attention-based interaction between visual and topological representations. This token-level fusion strategy aims to enrich the learned representation with structural information while preserving the semantic capabilities of the ViT backbone, thereby providing a topology-aware approach to retinal disease classification.

\begin{figure*}[t!]
    \centering
     \includegraphics[width=.8\linewidth]{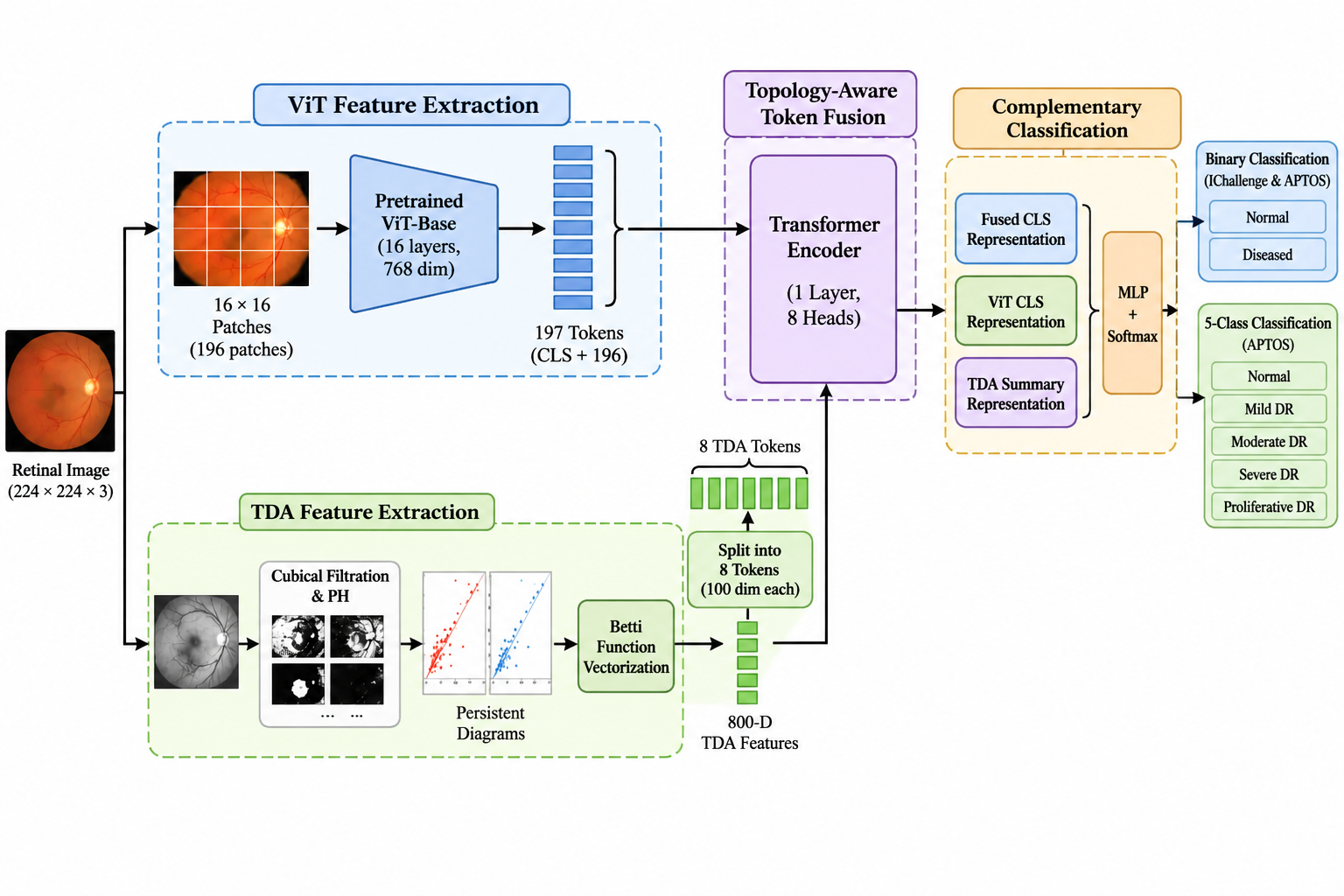}
     \caption{Overall architecture of the proposed ViT-TDA framework. 
The retinal fundus image is processed through parallel Vision Transformer 
and topological feature extraction branches. The resulting visual and 
topological tokens are integrated using a Transformer encoder. The fused 
representation, original ViT CLS representation, and mean TDA-token 
representation are concatenated and passed to the classification head 
for retinal disease prediction.}
\label{fig:vit_tda_architecture}
     \label{fig:CNN}
\vspace{-.in}
 \end{figure*}

\section{Methodology}
\label{sec:method}

This section describes the proposed \textit{ViT-TDA} framework for retinal disease classification. The framework integrates deep visual representations extracted by a pretrained Vision Transformer (ViT) with complementary topological descriptors obtained through Topological Data Analysis (TDA). The proposed architecture consists of four main components: (i) ViT-based visual feature extraction, (ii) TDA-based structural feature extraction, (iii) transformer-based token-level fusion, and (iv) classification and model optimization. Unlike conventional feature-level concatenation, ViT-TDA represents topological descriptors as a sequence of learnable tokens and jointly processes them with the original ViT tokens. This design enables the model to learn interactions between global visual information and topological characteristics of retinal images. The overall architecture of the proposed framework is illustrated in Fig.~\ref{fig:vit_tda_architecture}.

\subsection{Vision Transformer Feature Extraction}
\label{subsec:vit_features}

Let an input retinal fundus image be represented by
\begin{equation}
\mathbf{I} \in \mathbb{R}^{H \times W \times 3},
\end{equation}
where $H$ and $W$ denote the image height and width, respectively, and the three channels correspond to RGB color information. Each image is resized to $224 \times 224$ pixels to match the input resolution of the pretrained ViT-Base architecture. The pixel intensities are initially scaled to the interval $[0,1]$:

\begin{equation}
\mathbf{I}_{r}
=
\frac{\mathbf{I}}{255},
\qquad
\mathbf{I}_{r}
\in [0,1]^{224 \times 224 \times 3}.
\end{equation}

During preprocessing, the images are normalized according to the input requirements of the pretrained network. The resulting normalized image is provided to the ViT backbone, which uses the pretrained \texttt{vit\_base\_patch16\_224.orig\_in21k\_ft\_in1k} architecture. The model has an embedding dimension of $d=768$ and uses a patch size of $16 \times 16$ pixels.

The input image is divided into non-overlapping patches, resulting in a total of

\begin{equation}
N =
\left(\frac{224}{16}\right)^2
=196
\end{equation}

image patches. Each patch is flattened and projected into the 768-dimensional embedding space through a learnable linear projection:

\begin{equation}
\mathbf{e}_i =
\mathbf{W}_e \operatorname{vec}(\mathbf{x}_i)
+\mathbf{b}_e,
\qquad i=1,\ldots,N,
\end{equation}

where $\mathbf{x}_i$ denotes the $i$-th image patch, and $\mathbf{W}_e$ and $\mathbf{b}_e$ represent the projection parameters.

A learnable classification token, denoted by $\mathbf{x}_{\mathrm{CLS}}$, is prepended to the patch sequence. Positional embeddings are incorporated to retain the spatial ordering of the image patches. Thus, the initial ViT representation is expressed as

\begin{equation}
\mathbf{Z}^{0}
=
\left[
\mathbf{x}_{\mathrm{CLS}},
\mathbf{e}_1+\mathbf{p}_1,
\ldots,
\mathbf{e}_{N}+\mathbf{p}_{N}
\right],
\end{equation}

where $\mathbf{p}_i$ denotes the positional embedding associated with the $i$-th patch. The resulting sequence contains 197 tokens, including one classification token and 196 image patch tokens.

The sequence is subsequently processed by the pretrained transformer encoder. Each transformer block employs multi-head self-attention (MSA) followed by a feed-forward network (FFN), allowing the model to capture contextual relationships between different image regions. The scaled dot-product attention operation is defined as

\begin{equation}
\operatorname{Attention}(\mathbf{Q},\mathbf{K},\mathbf{V})
=
\operatorname{Softmax}
\left(
\frac{\mathbf{Q}\mathbf{K}^{\top}}{\sqrt{d_k}}
\right)\mathbf{V},
\end{equation}

where $\mathbf{Q}$, $\mathbf{K}$, and $\mathbf{V}$ represent the query, key, and value matrices, respectively, and $d_k$ is the dimensionality of the key vectors.

After the final ViT encoder layer, the output sequence is represented as

\begin{equation}
\mathbf{V}
=
\operatorname{ViT}(\mathbf{I})
\in \mathbb{R}^{197 \times 768}.
\end{equation}

The original ViT classification representation is retained as

\begin{equation}
\mathbf{v}_{\mathrm{CLS}}
=
\mathbf{V}_{0}
\in \mathbb{R}^{768}.
\end{equation}

The complete ViT output sequence, rather than only the classification token, is passed to the subsequent fusion module. This allows the proposed architecture to preserve spatially distributed visual information during interaction with the topological representations.

\subsection{Topological Feature Extraction from Retinal Images}
\label{subsec:tda_features}

To complement the visual representations learned by ViT, we employ Topological Data Analysis (TDA) to characterize the structural properties of retinal images. In particular, persistent homology (PH) is used to quantify the evolution of topological structures across multiple intensity thresholds. Unlike conventional appearance-based descriptors, topological features provide information about the connectivity and organization of image structures, including connected components and enclosed regions.

\subsubsection{Cubical Filtration Construction}

For a given retinal image, let

\begin{equation}
\mathbf{G}
=
[g_{ij}]
\in \mathbb{R}^{H \times W}
\end{equation}

denote a scalar-valued image representation, where $g_{ij}$ is the intensity value associated with pixel $(i,j)$. Depending on the image representation, $\mathbf{G}$ can correspond to a grayscale image or an individual scalar-valued color channel.

Persistent homology requires a nested sequence of topological spaces, referred to as a filtration. For image data, this sequence can be constructed using cubical complexes, in which pixels and their spatial relationships define the underlying topological structure.

In this study, a sublevel filtration is constructed by progressively activating pixels according to their intensity values. Let the filtration thresholds be

\begin{equation}
t_1 < t_2 < \cdots < t_N,
\end{equation}

where $N=255$ represents the number of intensity thresholds considered. At each threshold $t_n$, the corresponding cubical complex is defined as

\begin{equation}
\mathcal{K}_{t_n}
=
\left\{
\Delta_{ij}
\mid
g_{ij}\leq t_n
\right\},
\end{equation}

where $\Delta_{ij}$ denotes the cubical cell associated with pixel $(i,j)$. As the threshold increases, additional pixels become active, producing a nested sequence:

\begin{equation}
\mathcal{K}_{t_1}
\subseteq
\mathcal{K}_{t_2}
\subseteq
\cdots
\subseteq
\mathcal{K}_{t_N}.
\end{equation}

This filtration captures the evolution of the image's topological structure over the intensity range. The choice of filtration is important because different intensity representations can produce different topological patterns. Consequently, the filtration provides a mechanism for identifying structural information that may be relevant to distinguishing retinal conditions.

\subsubsection{Persistent Homology and Persistence Diagrams}

Following filtration construction, persistent homology is applied to track the appearance and disappearance of topological features across the sequence of cubical complexes. Each topological feature is characterized by its birth and death thresholds, denoted by $b_\sigma$ and $d_\sigma$, respectively.

For a homological dimension $k$, the corresponding persistence diagram is expressed as

\begin{equation}
\operatorname{PD}_k(\mathbf{G})
=
\left\{
(b_\sigma,d_\sigma)
\mid
\sigma \text{ is a persistent } k\text{-dimensional feature}
\right\}.
\end{equation}

The birth value indicates the threshold at which a feature first appears, whereas the death value indicates the threshold at which it disappears or merges with another feature. The persistence of a feature is therefore given by

\begin{equation}
\operatorname{pers}(\sigma)
=
d_\sigma-b_\sigma.
\end{equation}

For two-dimensional image analysis, the primary homological dimensions considered in this study are $k=0$ and $k=1$. The zeroth homology group, $H_0$, describes connected components, while the first homology group, $H_1$, characterizes loops or holes in the image structure~\cite{hatcher2002algebraic}.

Accordingly, the two persistence diagrams are represented as

\begin{equation}
\operatorname{PD}_0(\mathbf{G})
\quad \text{and} \quad
\operatorname{PD}_1(\mathbf{G}).
\end{equation}

These diagrams provide a multiscale description of the structural organization of retinal image patterns.

\subsubsection{Betti Function Vectorization}

Persistence diagrams consist of birth-death pairs and cannot be directly incorporated into conventional neural network architectures without an appropriate representation. Therefore, the topological information is transformed into numerical descriptors using Betti functions~\cite{ali2023survey}.

The $k$-th Betti function, denoted by $\beta_k(t)$, counts the number of $k$-dimensional topological features that remain present at a given threshold $t$. Specifically,

\begin{equation}
\beta_k(t)
=
\#\left\{
(b,d)\in\operatorname{PD}_k(\mathbf{G})
\mid
b\leq t<d
\right\},
\end{equation}

where $\#$ denotes the number of persistent features satisfying the specified condition.

For two-dimensional images, the Betti functions of interest are

\begin{equation}
\beta_0(t)
=
\text{number of connected components},
\end{equation}

and

\begin{equation}
\beta_1(t)
=
\text{number of holes or loops}.
\end{equation}

Evaluating these functions over the selected filtration thresholds produces numerical representations of the topological characteristics of the image. In general, the vectorized Betti representation can be written as

\begin{equation}
\boldsymbol{\beta}_k(\mathbf{G})
=
[
\beta_k(t_1),
\beta_k(t_2),
\ldots,
\beta_k(t_N)
].
\end{equation}

The resulting descriptors are organized into a fixed-length topological feature vector for each retinal image:

\begin{equation}
\mathbf{u}_{\mathrm{TDA}}
\in \mathbb{R}^{800}.
\end{equation}

These 800-dimensional descriptors are precomputed and associated with their corresponding retinal images. During model training, the image and its topological descriptor are supplied together to ensure that both modalities represent the same sample.

Before fusion, the TDA features are standardized independently within each training fold. Let $\mu_j$ and $\sigma_j$ denote the mean and standard deviation of the $j$-th TDA feature calculated using the training samples. The standardized feature is obtained as

\begin{equation}
\widetilde{u}_{ij}
=
\frac{u_{ij}-\mu_j}{\sigma_j},
\end{equation}

where $u_{ij}$ denotes the original value of feature $j$ for sample $i$. To limit the influence of extreme feature values, the standardized descriptors are clipped to the interval $[-5,5]$:

\begin{equation}
\widehat{u}_{ij}
=
\min\left(
5,
\max(-5,\widetilde{u}_{ij})
\right).
\end{equation}

Importantly, the normalization parameters are estimated exclusively from the training portion of each fold and subsequently applied to the corresponding evaluation data. This prevents information from the evaluation fold from influencing TDA feature standardization.

\subsection{Topology-Aware Token-Level Fusion Architecture}
\label{subsec:fusion}

The central component of the proposed ViT-TDA framework is a transformer-based fusion module that jointly processes the visual and topological representations. Instead of concatenating the two feature vectors directly, the proposed approach transforms the TDA descriptor into a sequence of learnable tokens and combines this sequence with the original ViT tokens.

\subsubsection{TDA Token Generation}

Let the standardized topological descriptor for an image be

\begin{equation}
\widehat{\mathbf{u}}_{\mathrm{TDA}}
\in \mathbb{R}^{D},
\end{equation}

where $D=800$ represents the number of TDA features used in the implementation. We divide this vector into $T=8$ approximately equal-sized chunks. The number of features assigned to each chunk is

\begin{equation}
C
=
\left\lceil
\frac{D}{T}
\right\rceil.
\end{equation}

For the current implementation,

\begin{equation}
C
=
\left\lceil
\frac{800}{8}
\right\rceil
=
100.
\end{equation}

More generally, if $D$ is not divisible by $T$, zero-padding is applied to obtain a vector of length $TC$. The padded descriptor is reshaped into a matrix:

\begin{equation}
\mathbf{U}
=
\operatorname{Reshape}
\left(
\widehat{\mathbf{u}}_{\mathrm{TDA}}
\right)
\in \mathbb{R}^{T\times C}.
\end{equation}

Each chunk is independently projected into the ViT embedding space using a shared learnable linear projection followed by layer normalization:

\begin{equation}
\mathbf{t}_i
=
\operatorname{LayerNorm}
\left(
\mathbf{W}_{T}\mathbf{u}_i
+
\mathbf{b}_{T}
\right),
\end{equation}

where $\mathbf{u}_i\in\mathbb{R}^{C}$ denotes the $i$-th TDA chunk, and

\begin{equation}
\mathbf{W}_{T}
\in \mathbb{R}^{768\times C},
\qquad
\mathbf{b}_{T}
\in \mathbb{R}^{768}.
\end{equation}

The resulting TDA token sequence is

\begin{equation}
\mathbf{T}_{\mathrm{TDA}}
=
[
\mathbf{t}_1,
\mathbf{t}_2,
\ldots,
\mathbf{t}_T
]
\in \mathbb{R}^{8\times768}.
\end{equation}

To retain the identity and ordering of the individual TDA chunks, learnable positional embeddings are added to the projected tokens. In addition, modality-specific type embeddings are incorporated to distinguish topological tokens from visual tokens. Thus,

\begin{equation}
\widetilde{\mathbf{T}}_{\mathrm{TDA}}
=
\mathbf{T}_{\mathrm{TDA}}
+
\mathbf{P}_{\mathrm{TDA}}
+
\mathbf{E}_{\mathrm{TDA}},
\end{equation}

where

\begin{equation}
\mathbf{P}_{\mathrm{TDA}},
\mathbf{E}_{\mathrm{TDA}}
\in \mathbb{R}^{8\times768}
\end{equation}

represent the learned positional and type embeddings, respectively. The type embedding is shared across all eight TDA tokens.

\subsubsection{Joint Visual and Topological Token Representation}

The original ViT produces a sequence of 197 tokens:

\begin{equation}
\mathbf{V}
=
[
\mathbf{v}_{\mathrm{CLS}},
\mathbf{v}_1,
\ldots,
\mathbf{v}_{196}
]
\in \mathbb{R}^{197\times768}.
\end{equation}

A modality-specific type embedding is also added to the ViT sequence:

\begin{equation}
\widetilde{\mathbf{V}}
=
\mathbf{V}
+
\mathbf{E}_{\mathrm{ViT}},
\end{equation}

where $\mathbf{E}_{\mathrm{ViT}}$ represents the learnable ViT type embedding.

In addition to the original ViT classification token, the fusion architecture introduces a separate learnable classification token, denoted by $\mathbf{c}_{\mathrm{F}}$. This token acts as the global aggregation representation for the joint visual-topological sequence.

The complete input sequence to the fusion transformer is constructed as

\begin{equation}
\mathbf{S}^{0}
=
[
\mathbf{c}_{\mathrm{F}},
\widetilde{\mathbf{T}}_{\mathrm{TDA}},
\widetilde{\mathbf{V}}
].
\end{equation}

Consequently, the total number of tokens processed by the fusion transformer is

\begin{equation}
L
=
1+T+(1+N)
=
1+8+197
=
206.
\end{equation}

Therefore,

\begin{equation}
\mathbf{S}^{0}
\in
\mathbb{R}^{206\times768}.
\end{equation}

This joint representation preserves all original ViT tokens while introducing eight additional topological tokens and a separate fusion classification token.

\subsubsection{Transformer-Based Cross-Modal Interaction}

The combined sequence is processed by a transformer encoder consisting of one encoder layer with eight attention heads. This module enables the visual and topological tokens to interact through self-attention, allowing the network to learn complementary relationships between image appearance and structural information.

For the input sequence $\mathbf{S}^{0}$, the query, key, and value representations are calculated as

\begin{equation}
\mathbf{Q}
=
\mathbf{S}^{0}\mathbf{W}_{Q},
\qquad
\mathbf{K}
=
\mathbf{S}^{0}\mathbf{W}_{K},
\qquad
\mathbf{V}_{F}
=
\mathbf{S}^{0}\mathbf{W}_{V},
\end{equation}

where $\mathbf{W}_{Q}$, $\mathbf{W}_{K}$, and $\mathbf{W}_{V}$ are learnable projection matrices.

The multi-head self-attention operation is defined as

\begin{equation}
\operatorname{MSA}(\mathbf{Q},\mathbf{K},\mathbf{V}_{F})
=
\operatorname{Concat}
\left(
\operatorname{head}_1,\ldots,
\operatorname{head}_h
\right)\mathbf{W}_{O},
\end{equation}

where each attention head is computed as

\begin{equation}
\operatorname{head}_j
=
\operatorname{Softmax}
\left(
\frac{
\mathbf{Q}_j\mathbf{K}_j^{\top}
}{
\sqrt{d_k}
}
\right)
\mathbf{V}_{F,j},
\end{equation}

and $h=8$ denotes the number of attention heads.

The transformer encoder additionally employs a feed-forward network with a hidden dimension of 1024. Layer normalization, residual connections, and dropout are used to support stable representation learning. The encoder output is expressed as

\begin{equation}
\mathbf{S}^{1}
=
\operatorname{TransformerEncoder}
(\mathbf{S}^{0}),
\end{equation}

where

\begin{equation}
\mathbf{S}^{1}
\in
\mathbb{R}^{206\times768}.
\end{equation}

The output corresponding to the first token is extracted as the fused classification representation:

\begin{equation}
\mathbf{f}_{\mathrm{F}}
=
\mathbf{S}^{1}_{0}
\in \mathbb{R}^{768}.
\end{equation}

Because all 206 tokens participate in self-attention, the fused classification token can aggregate information from both the original ViT representation and the TDA tokens. Furthermore, the individual visual and topological tokens can attend to one another, enabling bidirectional information exchange during fusion.

\subsubsection{Complementary Classification Representation}

To preserve the original modality-specific information alongside the jointly learned representation, the proposed architecture employs a complementary classification strategy. Specifically, three representations are combined:

\begin{enumerate}
    \item The fused classification representation $\mathbf{f}_{\mathrm{F}}$, which captures joint visual-topological information.
    \item The original ViT classification representation $\mathbf{v}_{\mathrm{CLS}}$, which preserves the visual representation learned by the pretrained backbone before fusion.
    \item The mean TDA token representation $\mathbf{f}_{\mathrm{TDA}}$, which provides an aggregated summary of the topological descriptors.
\end{enumerate}

The TDA summary representation is calculated as

\begin{equation}
\mathbf{f}_{\mathrm{TDA}}
=
\frac{1}{T}
\sum_{i=1}^{T}\widetilde{\mathbf{t}}_i,
\end{equation}

where $\widetilde{\mathbf{t}}_i$ denotes the projected TDA token after incorporating its positional and type embeddings.

The three representations are concatenated to construct the final feature vector:

\begin{equation}
\mathbf{f}_{\mathrm{final}}
=
\mathbf{f}_{\mathrm{F}}
\oplus
\mathbf{v}_{\mathrm{CLS}}
\oplus
\mathbf{f}_{\mathrm{TDA}},
\end{equation}

where $\oplus$ denotes vector concatenation. Since each component has 768 dimensions, the final representation has a dimensionality of

\begin{equation}
\mathbf{f}_{\mathrm{final}}
\in \mathbb{R}^{2304}.
\end{equation}

The concatenated representation is subsequently passed through layer normalization and dropout before the final linear classification layer:

\begin{equation}
\mathbf{h}
=
\operatorname{Dropout}
\left(
\operatorname{LayerNorm}
(\mathbf{f}_{\mathrm{final}})
\right),
\end{equation}

\begin{equation}
\mathbf{o}
=
\mathbf{W}_{C}\mathbf{h}
+
\mathbf{b}_{C},
\end{equation}

where $\mathbf{o}\in\mathbb{R}^{K}$ represents the output logits and $K$ denotes the number of disease classes. The predicted class is obtained using

\begin{equation}
\widehat{y}
=
\operatorname*{arg\,max}_{k\in\{1,\ldots,K\}}
\operatorname{Softmax}(\mathbf{o})_k.
\end{equation}

This complementary classification strategy retains the original visual representation and the aggregated topological representation while incorporating their jointly learned fused representation. It therefore provides the classifier with multiple sources of complementary information rather than relying exclusively on the fused classification token.

\subsection{Hyperparameter Settings, Training Configuration, and Design Rationale}
\label{subsec:training}

The proposed ViT-TDA framework is implemented using PyTorch and the \texttt{timm} library. The pretrained ViT-Base backbone is initialized using ImageNet-21k pretraining followed by ImageNet-1k fine-tuning. The backbone and newly introduced fusion components are jointly optimized using separate learning rates to account for their different initialization and optimization requirements. The principal hyperparameter settings used in the implementation are summarized in Table~\ref{tab:hyperparameters}.

\subsubsection{Optimization and Training Strategy}

The model is trained using the cross-entropy loss function:

\begin{equation}
\mathcal{L}_{\mathrm{CE}}
=
-\frac{1}{B}
\sum_{i=1}^{B}
\log
\left(
\frac{
\exp(o_{i,y_i})
}{
\sum_{k=1}^{K}\exp(o_{i,k})
}
\right),
\end{equation}

where $B$ is the batch size, $K$ is the number of classes, $o_{i,k}$ denotes the predicted logit for class $k$ of sample $i$, and $y_i$ is the corresponding ground-truth label.

The AdamW optimizer is employed with a weight decay of $0.01$. Two separate learning rates are assigned to the model components:

\begin{equation}
\eta_{\mathrm{ViT}}=5\times10^{-5},
\qquad
\eta_{\mathrm{Head}}=1\times10^{-4},
\end{equation}

where $\eta_{\mathrm{ViT}}$ is the learning rate for the pretrained ViT backbone, while $\eta_{\mathrm{Head}}$ is used for the TDA projection layers, learnable embeddings, fusion transformer, and classification head.

A learning-rate schedule combining linear warm-up and cosine decay is adopted. During the first three epochs, the learning rate is gradually increased. Subsequently, cosine decay is applied according to

\begin{equation}
\eta(e)
=
\frac{\eta_{\max}}{2}
\left[
1+
\cos\left(
\pi
\frac{e-E_{\mathrm{warmup}}}
{E_{\mathrm{total}}-E_{\mathrm{warmup}}}
\right)
\right],
\end{equation}

where $e$ denotes the current epoch, $E_{\mathrm{warmup}}=3$, and $E_{\mathrm{total}}=40$.

To improve training stability, gradient clipping is applied with a maximum gradient norm of 1.0. The model is trained for a maximum of 40 epochs, with an early-stopping patience of 10 epochs. The batch size is set to 16. Random horizontal and vertical flipping are applied to training images for data augmentation. The TDA descriptors remain unchanged during these image transformations.







\begin{table*}[!t]
\centering
\caption{Principal hyperparameter settings of the proposed ViT-TDA framework.}
\label{tab:hyperparameters}
\renewcommand{\arraystretch}{1.15}
\begin{tabular}{ll}
\toprule
\textbf{Parameter} & \textbf{Setting} \\
\midrule
ViT backbone & ViT-Base, Patch16, 224 \\
Pretraining & ImageNet-21k / ImageNet-1k \\
Input resolution & $224\times224$ \\
Patch size & $16\times16$ \\
ViT embedding dimension & 768 \\
Number of ViT tokens & 197 \\
TDA feature dimension & 800 \\
Number of TDA tokens & 8 \\
Features per TDA token & 100 \\
Fusion sequence length & 206 \\
Fusion transformer layers & 1 \\
Attention heads & 8 \\
Feed-forward hidden dimension & 1024 \\
Fusion transformer dropout & 0.1 \\
Classification head dropout & 0.3 \\
Optimizer & AdamW \\
ViT learning rate & $5\times10^{-5}$ \\
Fusion/head learning rate & $1\times10^{-4}$ \\
Weight decay & 0.01 \\
Batch size & 16 \\
Maximum epochs & 40 \\
Warm-up epochs & 3 \\
Early-stopping patience & 10 \\
Gradient clipping norm & 1.0 \\
Cross-validation & 5-fold stratified \\
Random seed & 42 \\
Training data augmentation & Horizontal and vertical flips \\
\bottomrule
\end{tabular}
\end{table*}

\section{Experiments}
\label{sec:experiments}

\subsection{Datasets} \label{sec:datasets}

To evaluate the effectiveness of the proposed ViT-TDA model for retinal disease classification, we conducted experiments using two publicly available benchmark fundus image datasets: IChallenge-AMD and APTOS 2019. These datasets enable the evaluation of the proposed approach across age-related macular degeneration (AMD) and diabetic retinopathy (DR) classification tasks. The key characteristics of the datasets are summarized in \Cref{tab:datasets}. Additional information regarding image acquisition, resolution, and camera specifications can be found in~\cite{li2021applications}.

\begin{table}[b]
\centering
\caption{ Benchmark datasets for fundus images. \label{tab:datasets}}
\setlength\tabcolsep{2 pt}
\small
\begin{tabular}{lcccc} 
\toprule
\textbf{Dataset} & \textbf{Disease} &  \textbf{Total} & \textbf{Normal} & \textbf{Abnormal}   \\
\midrule
APTOS 2019
& DR & 3662 & 1805 & 1857   \\

IChallenge-AMD 
& AMD & 400 & 311 & 89  \\

\bottomrule
\end{tabular} 
\end{table}

\smallskip
\noindent\textbf{IChallenge-AMD dataset.}
The IChallenge-AMD dataset was introduced as part of the Automatic Detection of Age-related Macular Degeneration (ADAM) Challenge, held as a satellite event of the IEEE International Symposium on Biomedical Imaging (ISBI 2020)~\cite{fang2022adam, ichallenge-amd}. The dataset contains 1,200 retinal fundus images acquired at two different resolutions: $2124\times2056$ pixels (824 images) and $1444\times1444$ pixels (376 images). However, ground-truth annotations are available for only 400 images. Following commonly adopted experimental settings, we used these 400 labeled images in our experiments. Among them, 89 images are annotated as AMD, while the remaining 311 images correspond to healthy eyes. Accordingly, we formulated AMD screening as a binary classification task, distinguishing between healthy and AMD-affected retinal images.

\smallskip
\noindent\textbf{APTOS 2019 dataset.}
The APTOS 2019 dataset was released for a Kaggle competition focused on automated diabetic retinopathy diagnosis~\cite{aptos2019}. APTOS stands for the Asia Pacific Tele-Ophthalmology Society, and the dataset was provided by Aravind Eye Hospital, India. The fundus images exhibit varying spatial resolutions, ranging from $474\times358$ to $3388\times2588$ pixels. Each image is assigned a diabetic retinopathy (DR) severity grade from 0 to 4: grade 0 (No DR), grade 1 (Mild DR), grade 2 (Moderate DR), grade 3 (Severe DR), and grade 4 (Proliferative DR). The corresponding numbers of images in these five categories are 1,805, 370, 999, 193, and 295, respectively, giving a total of 3,662 labeled images.

We evaluated the proposed model on APTOS using two classification settings. In the binary classification setting, grade 0 images were considered normal, whereas grades 1--4 were grouped into a single DR-positive category. This resulted in 1,805 normal images and 1,857 DR-affected images. In the five-class setting, the original DR severity grades were retained to evaluate the model's ability to distinguish between different stages of disease severity. The original competition dataset also included 1,928 test images. However, their ground-truth labels were not publicly released. Therefore, our experiments were conducted using the 3,662 labeled images. Results are reported separately for the binary and five-class classification tasks.

\subsection{Experimental Setup}
\label{sec:experimental_setup}

\noindent\textbf{Data Partitioning and Evaluation Protocol.}
The experimental data partitioning strategy differs between the 
APTOS 2019 and IChallenge-AMD datasets, following the evaluation 
protocols adopted in our experiments.

For the APTOS 2019 dataset, we employ a 90:10 training-to-testing 
split for both binary and five-class classification tasks. The 
dataset is randomly partitioned into training and testing subsets, 
while maintaining the class distribution as closely as possible 
in each subset. The same partitioning strategy is used for both 
classification settings to ensure consistency in the evaluation 
of the proposed model. For the IChallenge-AMD dataset, we employ stratified 5-fold 
cross-validation on the 400 labeled retinal fundus images. The 
folds are constructed to preserve the proportion of healthy and 
AMD-affected samples as closely as possible. In each iteration, 
four folds are used for training and the remaining fold is used 
for testing. This process is repeated five times so that each 
sample is included in the test set exactly once. The final 
performance is reported as the mean and standard deviation 
across the five folds.

To facilitate a transparent comparison with existing approaches, 
the corresponding data partitioning and evaluation protocols 
are also indicated for the methods included in the comparative 
analysis (\Cref{tab:amd,tab:aptos_binary,tab:aptos_multiclass}). 
Since the experimental settings may vary across previously 
published studies, these differences are taken into account 
when interpreting the comparative results.

\noindent\textbf{Data Augmentation.}
Data augmentation is commonly employed in medical image classification 
to improve model generalization and reduce overfitting, particularly 
when training datasets are limited in size or exhibit class 
imbalance~\cite{goutam2022comprehensive}. In our experiments, random 
horizontal and vertical flipping is applied exclusively to the 
training images. These transformations increase the diversity of 
the training samples while preserving the underlying diagnostic 
characteristics of retinal fundus images.

Importantly, no data augmentation or synthetic sample generation is 
applied to the test images. All evaluation is performed using the 
original, unmodified test images to ensure that the reported 
performance reflects the model's predictions on the actual input 
data. Furthermore, no augmentation is applied during the extraction 
of the precomputed TDA features.


\smallskip
\noindent\textbf{Implementation and Code Availability.}
The proposed ViT-TDA model is implemented using the PyTorch framework. 
The implementation and experimental code will be made publicly 
available at the following link:
\footnote{\url{[Insert GitHub repository URL here]}}.

\section{Results}
\label{sec:results}

\noindent\textbf{AMD Detection Results:}
Table~\ref{tab:amd} presents the comparative performance of the proposed ViT-TDA Token Fusion model and existing approaches for binary AMD classification on the \textit{IChallenge-AMD} dataset. The proposed framework achieves an accuracy of $94.25\% \pm 0.68\%$, outperforming all listed comparative methods. In particular, it improves upon S2C2L, which reports an accuracy of $92.50\%$, by 1.75 percentage points, and exceeds DCNN, which achieves $91.7\%$, by 2.55 percentage points. Compared with Topo-CNN and HOG-CNN, both of which report an accuracy of $92.8\%$, the proposed model demonstrates an improvement of 1.45 percentage points. These results highlight the effectiveness of integrating topological descriptors with the global visual representations learned by the Vision Transformer.

In terms of precision, the proposed model achieves $90.93\% \pm 0.60\%$, demonstrating a strong ability to correctly identify AMD-positive predictions. However, this value remains below the $94.8\%$ precision reported by Topo-CNN and HOG-CNN. Regarding recall, ViT-TDA achieves $83.27\% \pm 0.87\%$, exceeding the $82.35\%$ reported by S2C2L and the recall values of several other comparative approaches. This indicates an improved capacity to identify abnormal cases, although the reported recall remains below the $84.5\%$ achieved by Rotation S. Furthermore, the proposed framework obtains an AUC of $95.78\% \pm 0.16\%$, demonstrating strong discriminative capability. Although this value is lower than the $97.5\%$ reported by S2C2L, it exceeds the AUC values of DCNN, Topo-CNN, and HOG-CNN. Overall, the proposed ViT-TDA framework achieves the highest reported accuracy among the compared methods, while maintaining competitive precision, recall, and AUC. The observed improvements suggest that token-level integration of topological and visual representations provides complementary information that can enhance AMD classification performance.

\noindent\textbf{Statistical Analysis of AMD Detection Results:}
To assess the stability of the proposed framework, AMD classification performance is evaluated using 5-fold cross-validation, with the results reported as mean $\pm$ standard deviation across folds. The proposed ViT-TDA model achieves an accuracy of $94.25\% \pm 0.68\%$, precision of $90.93\% \pm 0.60\%$, recall of $83.27\% \pm 0.87\%$, F1-score of $91.39\% \pm 0.14\%$, and AUC of $95.78\% \pm 0.16\%$. The relatively small standard deviations observed across the reported metrics indicate limited variation in performance across the evaluation folds, suggesting that the framework exhibits consistent behavior under different train--test partitions. In particular, the low variability in F1-score and AUC supports the stability of the learned representations and the model's discriminative performance. Nevertheless, these cross-validation statistics should be interpreted as estimates of performance variability rather than direct evidence of statistical significance. Since the raw predictions and fold-level results of the previously published methods are unavailable, paired statistical significance tests cannot be consistently performed across all comparative approaches. Accordingly, the observed performance differences are interpreted as empirical improvements, rather than statistically conclusive evidence of superiority.

\noindent\textbf{DR Detection Results:}
We evaluate the proposed ViT-TDA Token Fusion framework for diabetic retinopathy (DR) classification on the APTOS 2019 dataset under binary and five-class classification settings, as presented in \Cref{tab:aptos_binary} and \Cref{tab:aptos_multiclass}, respectively. In the binary classification setting (\Cref{tab:aptos_binary}), the proposed model achieves an accuracy of $99.18\%$, a precision of $98.40\%$, a recall of $99.98\%$, and an AUC of $99.52\%$. The obtained accuracy surpasses that of SCL~\cite{islam2022applying}, which reports $98.4\%$, as well as Topo-CNN and HOG-CNN~\cite{ahmed2025topo,ahmed2026hog}, both of which achieve $98.5\%$. Furthermore, the proposed framework improves upon the AUC of SCL ($98.9\%$) and the reported AUC of Topo-CNN and HOG-CNN ($99.2\%$), achieving the highest AUC among the listed methods. Although OcuViT~\cite{ahmed2025ocuvit} reports a slightly higher precision of $98.6\%$, the proposed model achieves a substantially higher recall and overall accuracy. These results indicate that ViT-TDA provides a favorable balance between precision and sensitivity while demonstrating strong discriminative performance for binary DR detection.

\noindent\textbf{Five-Class DR Classification Results:}
The performance of the proposed ViT-TDA Token Fusion framework for five-class diabetic retinopathy (DR) severity classification on the APTOS 2019 dataset is presented in \Cref{tab:aptos_multiclass}. This task is particularly challenging due to the need to distinguish between multiple DR severity levels with varying degrees of pathological manifestations. The proposed framework achieves a precision of $88.02\%$, a recall of $88.28\%$, an accuracy of $88.28\%$, and an AUC of $94.61\%$. In terms of accuracy, the proposed model outperforms OcuViT~\cite{ahmed2025ocuvit}, which achieves $86.2\%$, by 2.08 percentage points, and MobileNetV2-SVM~\cite{singh2024mobilenetv2}, which reports $85.0\%$, by 3.28 percentage points. Furthermore, the proposed framework achieves the highest reported precision and recall among the compared methods, indicating improved classification performance and sensitivity across the five DR severity categories. Although OcuViT achieves a marginally higher AUC of $94.7\%$, the proposed model obtains a competitive AUC of $94.61\%$, outperforming SCL~\cite{islam2022applying} ($93.8\%$) and MobileNetV2-SVM ($92.0\%$). These results suggest that the proposed ViT-TDA framework provides a favorable balance between classification accuracy, precision, and recall in multiclass DR diagnosis. The performance gains can be attributed to the integration of topological descriptors with the complete ViT token sequence, allowing the model to exploit complementary structural and visual representations. The inclusion of the fused CLS token, direct ViT CLS representation, and averaged TDA token features further enriches the final classification representation. Overall, the results demonstrate the potential of topology-aware token fusion for improving the discrimination of DR severity levels.

\begin{table*}[t]
\centering
\caption{Comparative Performance of the Proposed ViT-TDA
Model and Existing Methods for AMD Classification on the
IChallenge-AMD Dataset. The Best and Second-Best Results
Are Highlighted in Bold and Underlined, Respectively.}
\label{tab:amd}

\setlength{\tabcolsep}{4pt}
\footnotesize

\resizebox{\textwidth}{!}{%
\begin{tabular}{lccccccc}
\toprule
\textbf{Method} &
\textbf{Nor:Abn} &
\textbf{Train:Test} &
\textbf{Classes} &
\textbf{Precision (\%)} &
\textbf{Recall (\%)} &
\textbf{Accuracy (\%)} &
\textbf{AUC (\%)} \\
\midrule

Mem-Bank~\cite{wu2018unsupervised}
& 311:89 & 5-fold CV & 2
& 74.6 & 66.5 & 82.0 & 66.5 \\

Invariant~\cite{ye2019unsupervised}
& 311:89 & 5-fold CV & 2
& 83.2 & 74.5 & 86.6 & 71.6 \\

Decouple~\cite{feng2019self}
& 311:89 & 5-fold CV & 2
& 79.7 & 69.2 & 83.8 & 69.2 \\

Contrastive~\cite{chen2020simple}
& 311:89 & 5-fold CV & 2
& 73.5 & 68.1 & 82.5 & 68.1 \\

Rotation S~\cite{li2021rotation}
& 311:89 & 5-fold CV & 2
& 84.5 & 77.2 & 87.6 & 77.2 \\

CycleGAN~\cite{zhang2021joint}
& 933:267 & 5-fold CV & 2
& 77.1 & 80.6 & 87.3 & 86.2 \\

DCNN~\cite{chakraborty2022dcnn}
& 311:89 & 10-fold CV & 2
& 84.9 & 76.0 & 91.7 & 88.0 \\

S2C2L~\cite{bi2024self}
& 311:89 & 5-fold CV & 2
& 82.35 & \underline{82.35}
& 92.5 & \textbf{97.5} \\

Topo-CNN~\cite{ahmed2025topo}
& 311:89 & 5-fold CV & 2
& \textbf{94.8} & 72.0
& \underline{92.8} & 94.5 \\

HOG-CNN~\cite{ahmed2026hog}
& 311:89 & 5-fold CV & 2
& \textbf{94.8} & 72.0
& \underline{92.8} & 94.5 \\

\midrule

\textbf{ViT-TDA (Ours)}
& 311:89 & 5-fold CV & 2
& \underline{90.9}
& \textbf{83.3}
& \textbf{94.3}
& \underline{95.8} \\

\bottomrule
\end{tabular}%
}
\end{table*}

\begin{table*}[t]
\centering
\caption{Comparative Performance of the Proposed ViT-TDA
Model and Existing Methods for Binary Diabetic Retinopathy
Classification on the APTOS 2019 Dataset. The Best and
Second-Best Results Are Highlighted in Bold and Underlined,
Respectively.}
\label{tab:aptos_binary}

\setlength{\tabcolsep}{4pt}
\footnotesize

\resizebox{\textwidth}{!}{%
\begin{tabular}{lccccccc}
\toprule
\textbf{Method} &
\textbf{Nor:Abn} &
\textbf{Train:Test} &
\textbf{Classes} &
\textbf{Precision (\%)} &
\textbf{Recall (\%)} &
\textbf{Accuracy (\%)} &
\textbf{AUC (\%)} \\
\midrule

D-Net121~\cite{chaturvedi2020automated}
& 1805:1857 & 85:15 & 2
& 86.0 & 87.0 & 94.4 & -- \\

ConvNet~\cite{bodapati2020blended}
& 1805:1857 & 80:20 & 2
& -- & -- & 96.1 & -- \\

DRISTI~\cite{kumar2021dristi}
& 1805:1857 & 85:15 & 2
& -- & -- & 97.1 & -- \\

C-DNN~\cite{bodapati2021composite}
& 1805:1857 & 85:15 & 2
& 98.0 & 98.0 & 97.8 & -- \\

LBCNN~\cite{macsik2022local}
& 1805:1857 & 80:20 & 2
& -- & -- & 96.6 & 98.7 \\

SCL~\cite{islam2022applying}
& 1805:1857 & 85:15 & 2
& 98.4 & 98.4
& 98.4 & 98.9 \\

Self-supervised~\cite{long2024classification}
& 1805:1857 & 10-fold CV & 2
& -- & -- & 92.7 & -- \\

OcuViT~\cite{ahmed2025ocuvit}
& 1805:1857 & 85:15 & 2
& \textbf{98.6} & 97.6
& 98.0 & 98.03 \\

Topo-CNN~\cite{ahmed2025topo}
& 1805:1857 & 80:20 & 2
& \underline{98.5} & \underline{98.5}
& \underline{98.5} & \underline{99.2} \\

HOG-CNN~\cite{ahmed2026hog}
& 1805:1857 & 80:20 & 2
& \underline{98.5} & \underline{98.5}
& \underline{98.5} & \underline{99.2} \\

\midrule

\textbf{ViT-TDA (Ours)}
& 1805:1857 & 90:10 & 2
& 98.4 & \textbf{99.9}
& \textbf{99.2} & \textbf{99.5} \\

\bottomrule
\end{tabular}%
}
\end{table*}

\begin{table*}[t]
\centering
\caption{Comparative Performance of the Proposed ViT-TDA
Model and Existing Methods for Five-Class Diabetic
Retinopathy Classification on the APTOS 2019 Dataset.
The Best and Second-Best Results Are Highlighted in Bold
and Underlined, Respectively.}
\label{tab:aptos_multiclass}

\setlength{\tabcolsep}{4pt}
\footnotesize

\resizebox{\textwidth}{!}{%
\begin{tabular}{lccccccc}
\toprule
\textbf{Method} &
\textbf{Nor:Abn} &
\textbf{Train:Test} &
\textbf{Classes} &
\textbf{Precision (\%)} &
\textbf{Recall (\%)} &
\textbf{Accuracy (\%)} &
\textbf{AUC (\%)} \\
\midrule

DRISTI~\cite{kumar2021dristi}
& 1805:1857 & 85:15 & 5
& 59.4 & 54.6 & 75.5 & -- \\

C-DNN~\cite{bodapati2021composite}
& 1805:1857 & 85:15 & 5
& -- & -- & 80.9 & -- \\

SCL~\cite{islam2022applying}
& 1805:1857 & 85:15 & 5
& 73.8 & 70.50 & 84.6 & 93.8 \\

Self-supervised~\cite{long2024classification}
& 1805:1857 & 10-fold CV & 5
& -- & -- & 62.4 & -- \\

MobileNetV2-SVM~\cite{singh2024mobilenetv2}
& 1805:1857 & -- & 5
& 72.0 & 74.8 & 85.0 & 92.0 \\

OcuViT~\cite{ahmed2025ocuvit}
& 1805:1857 & 80:20 & 5
& \underline{86.1} & \underline{86.2}
& \underline{86.2} & \textbf{94.7} \\

Topo-CNN~\cite{ahmed2025topo}
& 1805:1857 & 80:20 & 5
& 86.0 & 78.6 & 83.2 & 94.2 \\

HOG-CNN~\cite{ahmed2026hog}
& 1805:1857 & 80:20 & 5
& 86.0 & 78.6 & 83.2 & 94.2 \\

\midrule

\textbf{ViT-TDA (Ours)}
& 1805:1857 & 90:10 & 5
& \textbf{88.0} & \textbf{88.3}
& \textbf{88.3} & \underline{94.6} \\

\bottomrule
\end{tabular}%
}
\end{table*}


\section{Discussion}
\label{sec:discussion}

The experimental findings demonstrate the effectiveness of the proposed ViT-TDA Token Fusion framework for retinal disease classification across different datasets and diagnostic settings. By integrating topological descriptors with Vision Transformer representations at the token level, the proposed approach provides a unified mechanism for learning complementary structural and visual features. Unlike conventional approaches that process handcrafted or topological descriptors independently from image representations, ViT-TDA enables direct interactions between topological tokens and image patch tokens through a shared transformer encoder. This design allows the model to exploit both global visual information and complementary topological characteristics when constructing its final classification representation.

The results on the IChallenge-AMD dataset demonstrate the effectiveness of the proposed framework for binary AMD detection. ViT-TDA achieves an accuracy of $94.25\% \pm 0.68\%$ and an AUC of $95.78\% \pm 0.16\%$, outperforming the listed comparative methods in terms of accuracy. In particular, the accuracy improvement over S2C2L and DCNN highlights the potential benefit of incorporating topological information into transformer-based image representations. Although the proposed model does not achieve the highest precision or AUC among all compared approaches, its overall performance indicates a favorable balance between classification accuracy, precision, and recall. The relatively small standard deviations across the five cross-validation folds also suggest consistent performance under different data partitions.

For diabetic retinopathy classification on the APTOS 2019 dataset, the proposed framework demonstrates strong performance in both binary and five-class settings. In binary classification, ViT-TDA achieves an accuracy of $99.18\%$ and an AUC of $99.52\%$, exceeding the corresponding results of the compared methods. Its recall of $99.98\%$ further indicates strong sensitivity to abnormal retinal cases, although the reported precision of $98.40\%$ is slightly below the $98.6\%$ achieved by OcuViT. These results suggest that the proposed framework can effectively distinguish between normal and abnormal retinal images while maintaining strong discriminative performance.

The five-class DR classification task provides additional insight into the ability of the proposed model to distinguish between different disease severity levels. ViT-TDA achieves an accuracy of $88.28\%$, improving upon OcuViT and MobileNetV2-SVM by 2.08 and 3.28 percentage points, respectively. Furthermore, the proposed framework obtains the highest reported precision and recall among the compared methods, reaching $88.02\%$ and $88.28\%$, respectively. Although its AUC of $94.61\%$ is marginally below the $94.7\%$ reported by OcuViT, the overall results demonstrate the effectiveness of integrating topological representations for multiclass retinal disease classification. The improvement in classification accuracy suggests that the additional structural information may help the model distinguish between visually similar DR severity categories.

The ablation study provides further evidence of the contribution of the proposed fusion strategy. Across all three classification tasks, the combined ViT-TDA framework outperforms the standalone ViT baseline in the reported evaluation metrics. For binary DR classification, accuracy increases from $98.18\%$ to $99.18\%$, while AUC improves from $99.41\%$ to $99.52\%$. For five-class DR classification, accuracy improves from $86.18\%$ to $88.28\%$, accompanied by an increase in AUC from $94.05\%$ to $94.61\%$. Similarly, on IChallenge-AMD, accuracy increases from $90.75\%$ to $94.25\%$, and AUC improves from $95.62\%$ to $95.78\%$. These improvements indicate that incorporating TDA-derived tokens provides complementary information beyond the visual representations learned by the standalone ViT. Nevertheless, the ablation results should be interpreted with consideration of the reported evaluation protocols and the need for further controlled experiments to isolate the contribution of individual architectural components.

An important aspect of the proposed architecture is its token-level fusion mechanism. The standardized TDA feature vector is divided into eight segments, which are independently projected into 768-dimensional embeddings and supplemented with positional information. These tokens are concatenated with the complete sequence of 197 ViT tokens, allowing topological and visual representations to interact within a shared transformer encoder. Unlike feature-level concatenation performed only after independent feature extraction, this approach enables cross-modal interactions before the final classification stage. Furthermore, the classifier combines the fused CLS representation with the original ViT CLS token and the average TDA token representation. This complementary classification design preserves direct information from both modalities while incorporating their jointly learned representation. The use of gradient clipping and differential learning rates also helps stabilize optimization when adapting the pretrained ViT alongside newly introduced fusion layers.

Despite the encouraging results, several limitations should be acknowledged. First, the evaluation is conducted on a limited number of retinal image datasets, and additional experiments on larger and more diverse clinical datasets are necessary to establish broader generalizability. Second, differences in dataset partitions, cross-validation protocols, and experimental settings among previously published methods may influence direct performance comparisons. Third, although the proposed architecture integrates topological and visual representations, further analysis is required to identify which topological descriptors and token interactions contribute most strongly to the observed improvements. In addition, external validation, class-wise performance analysis, and statistical significance testing would provide stronger evidence of clinical reliability. In particular, the high recall obtained in binary DR classification should be further investigated using confusion matrices and independent test data.

 
\section{Ablation Study}
\label{sec:ablation}

The effectiveness of the proposed ViT-TDA framework is investigated by comparing the standalone TDA model, the ViT baseline, and the combined token fusion architecture, as reported in Table~\ref{tab:ablation}. The results demonstrate that the standalone ViT consistently provides stronger performance than the TDA-only model, highlighting the importance of visual representations for retinal disease classification. More importantly, integrating TDA features into the ViT architecture further improves performance across all three classification tasks.

For binary DR classification, the proposed framework improves precision from $98.21\%$ to $98.40\%$, recall from $98.21\%$ to $99.98\%$, F1-score from $98.18\%$ to $99.18\%$, accuracy from $98.18\%$ to $99.18\%$, and AUC from $99.41\%$ to $99.52\%$. Similarly, for five-class DR classification, precision increases from $86.26\%$ to $88.02\%$, recall from $86.18\%$ to $88.28\%$, accuracy from $86.18\%$ to $88.28\%$, and AUC from $94.05\%$ to $94.61\%$. The reported F1-score also improves to $90.20\%$. For AMD classification, the proposed framework achieves improvements in precision ($85.50\%$ to $90.93\%$), accuracy ($90.75\%$ to $94.25\%$), and AUC ($95.62\%$ to $95.78\%$), although recall decreases from $87.78\%$ to $83.27\%$. The F1-score increases from $86.21\%$ to $91.39\%$, according to the reported results.

Overall, the improvements in precision, F1-score, accuracy, and AUC indicate that topological descriptors provide complementary structural information that enriches the visual representations learned by ViT. Although recall decreases slightly in the AMD setting, the combined framework achieves higher overall accuracy and precision. These findings support the effectiveness of the proposed token-level fusion strategy across binary and multiclass retinal disease classification tasks.

\begin{table*}[htbp]
\centering
\caption{Ablation Study of the Proposed ViT-TDA Token Fusion
Framework on the APTOS and IChallenge-AMD Datasets.}
\label{tab:ablation}

\resizebox{\textwidth}{!}{%
\begin{tabular}{llcccccc}
\toprule
\textbf{Dataset} &
\textbf{Model} &
\textbf{\# Classes} &
\textbf{Precision (\%)} &
\textbf{Recall (\%)} &
\textbf{F1-score (\%)} &
\textbf{Accuracy (\%)} &
\textbf{AUC (\%)} \\
\midrule

\multirow{3}{*}{APTOS (Binary)}
& TDA-Attentions
& 2 & 56.15 & 56.45 & 56.30 & 55.59 & 53.90 \\

& ViT
& 2 & 98.21 & 98.21 & 98.18 & 98.18 & 99.41 \\

& \textbf{ViT-TDA Token Fusion}
& 2 & \textbf{98.40}
& \textbf{99.98}
& \textbf{99.18}
& \textbf{99.18}
& \textbf{99.52} \\

\midrule

\multirow{3}{*}{APTOS (5-Class)}
& TDA-Attentions
& 5 & 33.04 & 49.32 & 66.17 & 49.32 & 50.25 \\

& ViT
& 5 & 86.26 & 86.18 & 86.08 & 86.18 & 94.05 \\

& \textbf{ViT-TDA Token Fusion}
& 5 & \textbf{88.02}
& \textbf{88.28}
& \textbf{90.20}
& \textbf{88.28}
& \textbf{94.61} \\

\midrule

\multirow{3}{*}{IChallenge-AMD}
& TDA-Attentions
& 2 & 59.78 $\pm$ 0.36
& 33.79 $\pm$ 0.19
& 65.66 $\pm$ 0.12
& 82.00 $\pm$ 0.37
& 76.91 $\pm$ 0.49 \\

& ViT
& 2 & 85.50 $\pm$ 0.67
& 87.78 $\pm$ 0.72
& 86.21 $\pm$ 0.15
& 90.75 $\pm$ 0.88
& 95.62 $\pm$ 0.22 \\

& \textbf{ViT-TDA Token Fusion}
& 2 & \textbf{90.93 $\pm$ 0.60}
& \textbf{83.27 $\pm$ 0.87}
& \textbf{91.39 $\pm$ 0.14}
& \textbf{94.25 $\pm$ 0.68}
& \textbf{95.78 $\pm$ 0.16} \\

\bottomrule
\end{tabular}%
}
\end{table*}

\section{Limitations}
\label{sec:limitations}

Despite its promising performance, the proposed ViT-TDA framework has several limitations. First, its evaluation is based on a limited number of retinal imaging datasets, and further validation across larger, more diverse, and multi-center cohorts is needed to establish its generalizability. Second, the effectiveness of topological feature integration may depend on the quality of the input images and the selected TDA representation. Third, the additional token projection and fusion stages introduce computational overhead compared with a standard ViT. Finally, differences in datasets, evaluation protocols, and data splits across comparative studies may limit the fairness of direct performance comparisons.

\section{Conclusion}
\label{sec:conclusion}

This work presented ViT-TDA, a topology-aware Vision Transformer framework that integrates topological descriptors through token-level feature fusion for retinal disease classification. By projecting TDA features into learnable tokens and jointly processing them with ViT image tokens, the framework combines complementary structural and visual information. Experiments on APTOS binary DR, APTOS five-class DR, and IChallenge-AMD classification demonstrated improved performance over the ViT baseline, achieving accuracies of $99.18\%$, $88.28\%$, and $94.25\%$, respectively. The ablation results further highlight the benefit of incorporating topological information into visual representations. These findings suggest that topology-aware token fusion is a promising approach for retinal image analysis and provide a foundation for further research into robust and generalizable AI-assisted retinal disease classification.

\section{Future Work} \label{sec:future_work}

Future work will investigate the integration of additional topological representations, more efficient token fusion strategies, and explainability mechanisms to better understand the contribution of individual topological and visual tokens. Evaluation on external datasets and prospective clinical data will also be important for assessing robustness across imaging devices, patient populations, and acquisition conditions. The experimental findings suggest that topology-aware token fusion is a promising direction for combining structural information with transformer-based visual representations in automated retinal disease classification.

\section*{Statements and Declarations}

\textbf{Funding} \\
The author received no financial support for the research, authorship, or publication of this work.

\vspace{2mm}
\textbf{Author's Contribution} \\
FA conceptualized the study, downloaded the data, prepared the code, performed the data analysis and wrote the manuscript. FA reviewed and approved the final version of the manuscript.

\textbf{Acknowledgement} \\
The authors utilized an online platform to check and correct grammatical errors and to improve sentence readability.

\vspace{2mm}
\textbf{Competing interests} \\
The authors declare no conflict of interest.

\vspace{2mm}
\textbf{Ethics approval} \\
Not applicable. This study did not involve human participants or animals, and publicly available datasets were used.

\vspace{2mm}
\textbf{Consent to participate} \\
Not applicable.

\vspace{2mm}
\textbf{Consent for publication} \\
Not applicable.

\vspace{2mm}
\textbf{Data availability} \\
The datasets used in this study are publicly available. The APTOS 2019 dataset is accessible at \url{https://www.kaggle.com/c/aptos2019-blindness-detection}, and the IChallenge-AMD dataset was provided for the ADAM challenge as part of ISBI 2020.

\vspace{2mm}
\textbf{Materials availability} \\
Not applicable.

\vspace{2mm}
\textbf{Code availability} \\
The source code used in this study is publicly available at \url{will be available}.

\clearpage

\bibliographystyle{elsarticle-num-names}

\bibliography{refs}

@article{ahmed2026abd,
  title={ABD-TDA: Attention-Based Deep and Topological Feature Fusion for Histopathological Cancer Classification},
  author={Ahmed, Faisal},
  journal={arXiv preprint arXiv:2611.41840},
  year={2026}
}

@article{ahmed2026enhancing,
  title={Enhancing Brain Tumor Classification Using Vision Transformers with Colormap-Based Feature Representation on BRISC2025 Dataset},
  author={Ahmed, Faisal},
  journal={arXiv preprint arXiv:2603.21234},
  year={2026}
}

@article{ahmed2026four,
  title={Four-Stage Alzheimer's Disease Classification from MRI Using Topological Feature Extraction, Feature Selection, and Ensemble Learning},
  author={Ahmed, Faisal},
  journal={arXiv preprint arXiv:2601.00918},
  year={2026}
}

@article{ahmed2025colormap,
  title={Colormap-Enhanced Vision Transformers for MRI-Based Multiclass (4-Class) Alzheimer's Disease Classification},
  author={Ahmed, Faisal},
  journal={arXiv preprint arXiv:2512.16964},
  year={2025}
}

@article{rawat2025efficient,
  title={Efficient Breast and Ovarian Cancer Classification via ViT-Based Preprocessing and Transfer Learning},
  author={Rawat, Richa and Ahmed, Faisal},
  journal={arXiv preprint arXiv:2509.18553},
  year={2025}
}

@inproceedings{ahmed2026pseudocolorvit,
  title={Pseudocolorvit-cxr: Colormap-enhanced vision transformers for tuberculosis and pneumonia detection from grayscale chest x-ray images},
  author={Ahmed, Faisal},
  booktitle={2026 International Conference on Artificial Intelligence, Computer, Data Sciences and Applications (ACDSA)},
  pages={1--7},
  year={2026},
  organization={IEEE}
}

@article{ahmed2025repvit,
  title={Repvit-cxr: A channel replication strategy for vision transformers in chest x-ray tuberculosis and pneumonia classification},
  author={Ahmed, Faisal},
  journal={arXiv preprint arXiv:2509.08234},
  year={2025}
}

@article{ahmed2026topological,
  title={Topological signatures vs. gradient histograms: A comparative study for medical image classification},
  author={Ahmed, Faisal},
  journal={Biomedical Signal Processing and Control},
  volume={125},
  pages={110783},
  year={2026},
  publisher={Elsevier}
}

@article{ahmed2026bridging,
  title={Bridging Topology and Deep Representation Learning: A TDA-ViT Fusion Model for Four-Class Brain Tumor Classification},
  author={Ahmed, Faisal},
  journal={arXiv preprint arXiv:2606.00927},
  year={2026}
}

@inproceedings{yadav2023histopathological,
  title={Histopathological cancer detection with topological signatures},
  author={Yadav, Ankur and Ahmed, Faisal and Daescu, Ovidiu and Gedik, Reyhan and Coskunuzer, Baris},
  booktitle={2023 IEEE International Conference on Bioinformatics and Biomedicine (BIBM)},
  pages={1610--1619},
  year={2023},
  organization={IEEE}
}

@phdthesis{ahmed2023topological,
  title={Topological Machine Learning in Medical Image Analysis},
  author={Ahmed, Faisal},
  school = {The University of Texas at Dallas},
  year={2023}
}

@article{ahmed20253d,
  title={3D-TDA: Topological Feature Extraction from 3D MRI for Alzheimer's Disease Classification},
  author={Ahmed, Faisal},
  journal={Available at SSRN 5882122},
  year={2025}
}

@article{ahmed2025ocuvit,
  title={OcuViT: A Vision Transformer-Based Approach for Automated Diabetic Retinopathy and AMD Classification},
  author={Ahmed, Faisal and Uddin, MD Joshem},
  journal={Journal of Imaging Informatics in Medicine},
  pages={1--11},
  year={2025},
  publisher={Springer}
}

@article{ahmed2026hog,
  title={Hog-cnn: Integrating histogram of oriented gradients with convolutional neural networks for retinal image classification},
  author={Ahmed, Faisal},
  journal={Journal of Imaging Informatics in Medicine},
  pages={1--16},
  year={2026},
  publisher={Springer}
}

@article{ahmed2025histovit,
  title={HistoViT: Vision Transformer for Accurate and Scalable Histopathological Cancer Diagnosis},
  author={Ahmed, Faisal},
  journal={arXiv preprint arXiv:2508.11181},
  year={2025}
}

@article{ahmed2025transfer,
  title={Transfer learning with efficientnet for accurate leukemia cell classification},
  author={Ahmed, Faisal},
  journal={arXiv preprint arXiv:2508.06535},
  year={2025}
}

@article{ahmed2026brain,
  title={Brain Tumor Classification from 3D MRI Using Persistent Homology and Betti Features: A Topological Data Analysis Approach on BraTS2020},
  author={Ahmed, Faisal},
  journal={arXiv preprint arXiv:2603.13771},
  year={2026}
}

@article{ahmed2026hybrid,
  title={Hybrid Topological and Deep Feature Fusion for Accurate MRI-Based Alzheimer's Disease Severity Classification},
  author={Ahmed, Faisal},
  journal={arXiv preprint arXiv:2602.00956},
  year={2026}
}

@article{ahmed2025topo,
  title={Topo-CNN: Retinal Image Analysis with Topological Deep Learning},
  author={Ahmed, Faisal and Bhuiyan, Mohammad Alfrad Nobel and Coskunuzer, Baris},
  journal={Journal of Imaging Informatics in Medicine},
  pages={1--17},
  year={2025},
  publisher={Springer}
}

@article{ahmed2025robust,
  title={Robust five-class and binary diabetic retinopathy classification using transfer learning and data augmentation},
  author={Ahmed, Faisal and Alfrad Nobel Bhuiyan, Mohammad},
  journal={arXiv e-prints},
  pages={arXiv--2507},
  year={2025}
}

@inproceedings{ahmed2023topo,
  title={Topo-{CXR}: Chest {X}-ray {TB} and {P}neumonia {S}creening with {T}opological {M}achine {L}earning},
  author={Ahmed, Faisal and Nuwagira, Brighton and Torlak, Furkan and Coskunuzer, Baris},
  booktitle={Proceedings of the IEEE/CVF International Conference on Computer Vision},
  pages={2326--2336},
  year={2023}
}

@inproceedings{ahmed2023tofi,
  title={ToFi-ML: Retinal Image Screening with Topological Machine Learning},
  author={Ahmed, Faisal and Coskunuzer, Baris},
  booktitle={Annual Conference on Medical Image Understanding and Analysis},
  pages={281--297},
  year={2023},
  organization={Springer}
}

@inproceedings{touvron2021training,
  title={Training data-efficient image transformers \& distillation through attention},
  author={Touvron, Hugo and Cord, Matthieu and Douze, Matthijs and Massa, Francisco and Sablayrolles, Alexandre and J{\'e}gou, Herv{\'e}},
  booktitle={International Conference on Machine Learning (ICML)},
  pages={10347--10357},
  year={2021},
  organization={PMLR}
}

@article{chen2021transunet,
  title={TransUNet: Transformers make strong encoders for medical image segmentation},
  author={Chen, Jianpeng and Lu, Yongyi and Yu, Qihang and Luo, Xiangde and Adeli, Ehsan and Wang, Yan and Lu, Le and Yuille, Alan and Zhou, Yuyin},
  journal={arXiv preprint arXiv:2102.04306},
  year={2021}
}

@article{wang2022transformer,
  title={Transformer-based methods in medical imaging: A review},
  author={Wang, Xinyu and Chen, Jianpeng and You, Chong and Zhou, Yuyin},
  journal={Neurocomputing},
  volume={479},
  pages={79--97},
  year={2022},
  publisher={Elsevier}
}

@article{rao2021global,
  title={Global histopathological image classification using convolutional and vision transformer networks},
  author={Rao, Shekoofeh Azizi and others},
  journal={arXiv preprint arXiv:2106.15232},
  year={2021}
}

@article{zhao2023recent,
  title={Recent advances in deep learning for digital pathology image analysis: A comprehensive review with a focus on histopathological applications},
  author={Zhao, Yifan and Yang, Lu and Kong, Ruoyu and Xu, Ying and Zhang, Shaoting},
  journal={IEEE Transactions on Medical Imaging},
  year={2023},
  volume={42},
  number={7},
  pages={1692--1712},
  publisher={IEEE}
}

@article{attallah2023vision,
  title={Vision transformers in medical computer vision: A comprehensive survey},
  author={Attallah, Osama},
  journal={Computers in Biology and Medicine},
  volume={152},
  pages={106407},
  year={2023},
  publisher={Elsevier}
}

@article{zhou2024comprehensive,
  title={A comprehensive survey on deep learning for histopathological image analysis},
  author={Zhou, Kai and Lin, Han and Wang, Ruixue and Zhang, Shuai and Wang, Qiang},
  journal={Artificial Intelligence Review},
  volume={57},
  pages={213--268},
  year={2024},
  publisher={Springer}
}

@article{xu2023vision,
  title={Vision transformers for computational histopathology},
  author={Xu, Hongming and Xu, Qi and Cong, Fengyu and Kang, Jeonghyun and Han, Chu and Liu, Zaiyi and Madabhushi, Anant and Lu, Cheng},
  journal={IEEE Reviews in Biomedical Engineering},
  volume={17},
  pages={63--79},
  year={2023},
  publisher={IEEE}
}

@article{chen2024towards,
  title={Towards a general-purpose foundation model for computational pathology},
  author={Chen, Richard J and Ding, Tong and Lu, Ming Y and Williamson, Drew FK and Jaume, Guillaume and Song, Andrew H and Chen, Bowen and Zhang, Andrew and Shao, Daniel and Shaban, Muhammad and others},
  journal={Nature medicine},
  volume={30},
  number={3},
  pages={850--862},
  year={2024},
  publisher={Nature Publishing Group US New York}
}

@article{lu2024visual,
  title={A visual-language foundation model for computational pathology},
  author={Lu, Ming Y and Chen, Bowen and Williamson, Drew FK and Chen, Richard J and Liang, Ivy and Ding, Tong and Jaume, Guillaume and Odintsov, Igor and Le, Long Phi and Gerber, Georg and others},
  journal={Nature medicine},
  volume={30},
  number={3},
  pages={863--874},
  year={2024},
  publisher={Nature Publishing Group US New York}
}

@article{vorontsov2024foundation,
  title={A foundation model for clinical-grade computational pathology and rare cancers detection},
  author={Vorontsov, Eugene and Bozkurt, Alican and Casson, Adam and Shaikovski, George and Zelechowski, Michal and Severson, Kristen and Zimmermann, Eric and Hall, James and Tenenholtz, Neil and Fusi, Nicolo and others},
  journal={Nature medicine},
  volume={30},
  number={10},
  pages={2924--2935},
  year={2024},
  publisher={Nature Publishing Group US New York}
}

@inproceedings{dosovitskiy2020image,
  title={An image is worth 16x16 words: Transformers for image recognition at scale},
  author={Dosovitskiy, Alexey and Beyer, Lucas and Kolesnikov, Alexander and Weissenborn, Dirk and Zhai, Xiaohua and Unterthiner, Thomas and Dehghani, Mostafa and Minderer, Matthias and Heigold, Georg and Gelly, Sylvain and others},
  booktitle={International Conference on Learning Representations (ICLR)},
  year={2021}
}

@inproceedings{bi2024self,
  title={Self-Supervised Cross-Level Consistency Learning For Fundus Image Classification},
  author={Bi, Qi and Zheng, Hao and Sun, Xu and Yi, Jingjun and Zhang, Wentian and Huang, Yawen and Li, Yuexiang and Zheng, Yefeng},
  booktitle={ICASSP 2024-2024 IEEE International Conference on Acoustics, Speech and Signal Processing (ICASSP)},
  pages={1781--1785},
  year={2024},
  organization={IEEE}
}

@inproceedings{singh2024mobilenetv2,
  title={MobileNetV2-SVM Hybrid Model Classification of Diabetic Retinopathy effected Human Eye},
  author={Singh, Anmol Rattan and Singh, Gurjinder and Saluja, Nitin and Garg, Lokesh},
  booktitle={2024 Global Conference on Communications and Information Technologies (GCCIT)},
  pages={1--5},
  year={2024},
  organization={IEEE}
}

@inproceedings{long2024classification,
  title={A Classification Method for Diabetic Retinopathy Based on Self-supervised Learning},
  author={Long, Fei and Xiong, Haoren and Sang, Jun},
  booktitle={International Conference on Intelligent Computing},
  pages={347--357},
  year={2024},
  organization={Springer}
}

@article{nguyen2025deep,
  title={Deep Learning for Ophthalmology: The State-of-the-Art and Future Trends},
  author={Nguyen, Duy MH and Alam, Hasan Md Tusfiqur and Nguyen, Tai and Srivastav, Devansh and Profitlich, Hans-Juergen and Le, Ngan and Sonntag, Daniel},
  journal={arXiv preprint arXiv:2501.04073},
  year={2025}
}

@article{ashtari2024glaucoma,
  title={Glaucoma diagnosis in the era of deep learning: A survey},
  author={Ashtari-Majlan, Mona and Dehshibi, Mohammad Mahdi and Masip, David},
  journal={Expert Systems with Applications},
  volume={256},
  pages={124888},
  year={2024},
  publisher={Elsevier}
}

@article{koseoglu2023predictive,
  title={Predictive deep learning applications in ophthalmology},
  author={Koseoglu, Neslihan Dilruba and Liu, TA},
  journal={Rev. Ophthalmol},
  volume={17},
  number={4},
  year={2023}
}

@article{dow2023deep,
  title={A deep-learning algorithm to predict short-term progression to geographic atrophy on spectral-domain optical coherence tomography},
  author={Dow, Eliot R and Jeong, Hyeon Ki and Katz, Ella Arnon and Toth, Cynthia A and Wang, Dong and Lee, Terry and Kuo, David and Allingham, Michael J and Hadziahmetovic, Majda and Mettu, Priyatham S and others},
  journal={JAMA ophthalmology},
  volume={141},
  number={11},
  pages={1052--1061},
  year={2023},
  publisher={American Medical Association}
}

@article{silva2024automated,
  title={Automated machine learning for predicting diabetic retinopathy progression from ultra-widefield retinal images},
  author={Silva, Paolo S and Zhang, Dean and Jacoba, Cris Martin P and Fickweiler, Ward and Lewis, Drew and Leitmeyer, Jeremy and Curran, Katie and Salongcay, Recivall P and Doan, Duy and Ashraf, Mohamed and others},
  journal={JAMA ophthalmology},
  volume={142},
  number={3},
  pages={171--178},
  year={2024},
  publisher={American Medical Association}
}

@misc{WHO2023vision,
  author       = {World Health Organization},
  title        = {Blindness and Vision Impairment},
  year         = {2023},
  month        = {August},
  url          = {https://www.who.int/news-room/fact-sheets/detail/blindness-and-visual-impairment},
  note         = {Accessed: 2025-05-02}
}

@article{ali2023survey,
  title={A survey of vectorization methods in topological data analysis},
  author={Ali, Dashti and Asaad, Aras and Jimenez, Maria-Jose and Nanda, Vidit and Paluzo-Hidalgo, Eduardo and Soriano-Trigueros, Manuel},
  journal={IEEE Transactions on Pattern Analysis and Machine Intelligence},
  year={2023},
  publisher={IEEE}
}

@article{you2022application,
  title={Application of generative adversarial networks (GAN) for ophthalmology image domains: a survey},
  author={You, Aram and Kim, Jin Kuk and Ryu, Ik Hee and Yoo, Tae Keun},
  journal={Eye and Vision},
  volume={9},
  number={1},
  pages={1--19},
  year={2022},
  publisher={BioMed Central}
}

@article{fourcade2019deep,
  title={Deep learning in medical image analysis: A third eye for doctors},
  author={Fourcade, Arthur and Khonsari, Roman Hossein},
  journal={Journal of stomatology, oral and maxillofacial surgery},
  volume={120},
  number={4},
  pages={279--288},
  year={2019},
  publisher={Elsevier}
}

@article{singh2020explainable,
  title={Explainable deep learning models in medical image analysis},
  author={Singh, Amitojdeep and Sengupta, Sourya and Lakshminarayanan, Vasudevan},
  journal={Journal of imaging},
  volume={6},
  number={6},
  pages={52},
  year={2020},
  publisher={MDPI}
}

@article{bodapati2021composite,
  title={Composite deep neural network with gated-attention mechanism for {DR} severity classification},
  author={Bodapati, J. D. and et. al.},
  journal={J. Amb. Int. Hum. Compt.},
  volume={12},
  number={10},
  pages={9825--9839},
  year={2021},
  publisher={Springer}
}

@article{kumar2021dristi,
  title={DRISTI: a hybrid deep neural network for diabetic retinopathy diagnosis},
  author={Kumar, Gaurav and Chatterjee, Shraban and Chattopadhyay, Chiranjoy},
  journal={Signal, Image and Video Processing},
  volume={15},
  number={8},
  pages={1679--1686},
  year={2021},
  publisher={Springer}
}

@article{bodapati2020blended,
  title={Blended multi-modal deep convnet features for diabetic retinopathy severity prediction},
  author={Bodapati, J. D. and et. al.},
  journal={Electronics},
  volume={9},
  number={6},
  pages={914},
  year={2020},
  publisher={MDPI}
}

@article{chaturvedi2020automated,
  title={Automated diabetic retinopathy grading using deep convolutional neural network},
  author={Chaturvedi, Saket S and Gupta, Kajol and Ninawe, Vaishali and Prasad, Prakash S},
  journal={arXiv preprint arXiv:2004.06334},
  year={2020}
}

@article{islam2022applying,
  title={Applying supervised contrastive learning for the detection of {DR} and its severity levels from fundus images},
  author={Islam, Md Robiul and others},
  journal={Computers in Biology and Medicine},
  volume={146},
  pages={105602},
  year={2022},
  publisher={Elsevier}
}

@inproceedings{wu2018unsupervised,
  title={Unsupervised feature learning via non-parametric instance discrimination},
  author={Wu, Zhirong and Xiong, Yuanjun and Yu, Stella X and Lin, Dahua},
  booktitle={{CVPR}},
  pages={3733--3742},
  year={2018}
}

@article{fang2022adam,
  title={{ADAM} Challenge: Detecting Age-related Macular Degeneration from Fundus Images},
  author={Fang, Huihui and others},
  journal={IEEE Transactions on Medical Imaging},
  year={2022},
  publisher={IEEE}
}

@article{zhang2021joint,
  title={Joint optimization of CycleGAN and CNN classifier for detection and localization of retinal pathologies on color fundus photographs},
  author={Zhang, Ziyue and Ji, Zexuan and Chen, Qiang and Yuan, Songtao and Fan, Wen},
  journal={IEEE Journal of Biomedical and Health Informatics},
  volume={26},
  number={1},
  pages={115--126},
  year={2021},
  publisher={IEEE}
}

@inproceedings{chen2020simple,
  title={A simple framework for contrastive learning of visual representations},
  author={Chen, Ting and Kornblith, Simon and Norouzi, Mohammad and Hinton, Geoffrey},
  booktitle={ICML},
  pages={1597--1607},
  year={2020},
  organization={PMLR}
}

@inproceedings{feng2019self,
  title={Self-supervised representation learning by rotation feature decoupling},
  author={Feng, Zeyu and Xu, Chang and Tao, Dacheng},
  booktitle={{CVPR}},
  pages={10364--10374},
  year={2019}
}

@inproceedings{ye2019unsupervised,
  title={Unsupervised embedding learning via invariant and spreading instance feature},
  author={Ye, Mang and Zhang, Xu and Yuen, Pong C and Chang, Shih-Fu},
  booktitle={{CVPR}},
  pages={6210--6219},
  year={2019}
}

@misc{ichallenge-amd,
doi = {10.21227/dt4f-rt59},
author = {Fu, Huazhu and others},
publisher = {IEEE Dataport},
title = {{ADAM}: Automatic Detection challenge on {AMD}},
year = {2020} }

@article{goutam2022comprehensive,
  title={A Comprehensive Review of Deep Learning Strategies in Retinal Disease Diagnosis Using Fundus Images},
  author={Goutam, Balla and Hashmi, Mohammad Farukh and Geem, Zong Woo and Bokde, Neeraj Dhanraj},
  journal={IEEE Access},
  year={2022},
  publisher={IEEE}
}

@article{li2021rotation,
  title={Rotation-oriented collaborative self-supervised learning for retinal disease diagnosis},
  author={Li, Xiaomeng and Hu, Xiaowei and Qi, Xiaojuan and Yu, Lequan and Zhao, Wei and Heng, Pheng-Ann and Xing, Lei},
  journal={IEEE Transactions on Medical Imaging},
  volume={40},
  number={9},
  pages={2284--2294},
  year={2021},
  publisher={IEEE}
}

@article{chakraborty2022dcnn,
  title={DCNN-based prediction model for detection of {AMD} from color fundus images},
  author={Chakraborty, Rivu and . and Pramanik, Ankita},
  journal={Medical \& Bio. Eng. \& Comp.},
  volume={60},
  number={5},
  pages={1431--1448},
  year={2022},
  publisher={Springer}
}

@article{li2021applications,
  title={Applications of deep learning in fundus images: A review},
  author={Li, Tao and Bo, Wang and Hu, Chunyu and Kang, Hong and Liu, Hanruo and Wang, Kai and Fu, Huazhu},
  journal={Medical Image Analysis},
  volume={69},
  pages={101971},
  year={2021},
  publisher={Elsevier}
}

@article{sarhan2020machine,
  title={Machine learning techniques for ophthalmic data processing: a review},
  author={Sarhan, Mhd Hasan and others},
  journal={IEEE Journal of Biomedical and Health Informatics},
  volume={24},
  number={12},
  pages={3338--3350},
  year={2020},
  publisher={IEEE}
}

@article{orlando2018ensemble,
  title={An ensemble deep learning based approach for red lesion detection in fundus images},
  author={Orlando, Jos{\'e} Ignacio and others},
  journal={Computer methods and programs in biomedicine},
  volume={153},
  pages={115--127},
  year={2018},
  publisher={Elsevier}
}

@article{pratt2016convolutional,
  title={Convolutional neural networks for diabetic retinopathy},
  author={Pratt, Harry and Coenen, Frans and Broadbent, Deborah M and Harding, Simon P and Zheng, Yalin},
  journal={Procedia computer science},
  volume={90},
  pages={200--205},
  year={2016},
  publisher={Elsevier}
}

@article{macsik2022local,
  title={Local binary CNN for diabetic retinopathy classification on fundus images},
  author={Macsik, Peter and Pavlovicova, Jarmila and Goga, Jozef and Kajan, Slavomir},
  journal={Acta Polytech. Hung.},
  volume={19},
  number={7},
  pages={27--45},
  year={2022}
}

@article{camara2016inference,
  title={Inference of ancestral recombination graphs through topological data analysis},
  author={C{\'a}mara, Pablo G and Levine, Arnold J and Rabadan, Raul},
  journal={PLoS computational biology},
  volume={12},
  number={8},
  pages={e1005071},
  year={2016},
  publisher={Public Library of Science San Francisco, CA USA}
}

@article{stolz2021topological,
  title={Topological data analysis of task-based fMRI data from experiments on schizophrenia},
  author={Stolz, Bernadette J and others},
  journal={Journal of Physics: Complexity},
  volume={2},
  number={3},
  pages={035006},
  year={2021},
  publisher={IOP Publishing}
}

@article{qaiser2019fast,
  title={Fast and accurate tumor segmentation of histology images using persistent homology and deep convolutional features},
  author={Qaiser, Talha and Tsang, Yee-Wah and Taniyama, Daiki and Sakamoto, Naoya and Nakane, Kazuaki and Epstein, David and Rajpoot, Nasir},
  journal={Medical image analysis},
  volume={55},
  pages={1--14},
  year={2019},
  publisher={Elsevier}
}

@article{bendich2016persistent,
  title={Persistent homology analysis of brain artery trees},
  author={Bendich, Paul and Marron, James S and Miller, Ezra and Pieloch, Alex and Skwerer, Sean},
  journal={The annals of applied statistics},
  volume={10},
  number={1},
  pages={198},
  year={2016},
  publisher={NIH Public Access}
}

@article{kanari2018topological,
  title={A topological representation of branching neuronal morphologies},
  author={Kanari, Lida and others},
  journal={Neuroinformatics},
  volume={16},
  number={1},
  pages={3--13},
  year={2018},
  publisher={Springer}
}

@article{berry2020functional,
  title={Functional summaries of persistence diagrams},
  author={Berry, Eric and Chen, Yen-Chi and Cisewski-Kehe, Jessi and Fasy, Brittany Terese},
  journal={Journal of Applied and Computational Topology},
  volume={4},
  number={2},
  pages={211--262},
  year={2020},
  publisher={Springer}
}

@article{ting2019deep,
  title={Deep learning in ophthalmology: the technical and clinical considerations},
  author={Ting, Daniel SW and  others},
  journal={Progress in retinal and eye research},
  volume={72},
  pages={100759},
  year={2019},
  publisher={Elsevier}
}

@article{ting2019artificial,
  title={Artificial intelligence and deep learning in ophthalmology},
  author={Ting, Daniel Shu Wei and others},
  journal={British Journal of Ophthalmology},
  volume={103},
  number={2},
  pages={167--175},
  year={2019},
  publisher={BMJ Publishing Group Ltd}
}

@article{crawford2020predicting,
  title={Predicting clinical outcomes in glioblastoma: an application of topological and functional data analysis},
  author={Crawford, Lorin and et. al.},
  journal={J.Amer.Stat.Assoc.},
  volume={115},
  number={531},
  pages={1139--1150},
  year={2020},
  publisher={Taylor \& Francis}
}

@article{rieck2020uncovering,
  title={Uncovering the topology of time-varying fMRI data using cubical persistence},
  author={Rieck, Bastian and others},
  journal={{NeurIPS}},
  volume={33},
  pages={6900--6912},
  year={2020}
}

@book{hatcher2002algebraic,
  title={Algebraic Topology},
  author={Hatcher, Allen},
  year={2002},
  publisher={Cambridge University Press}
}

@article{lawson2019persistent,
  title={Persistent homology for the quantitative evaluation of architectural features in prostate cancer histology},
  author={Lawson, Peter and Sholl, Andrew B and Brown, J Quincy and Fasy, Brittany Terese and Wenk, Carola},
  journal={Scientific reports},
  volume={9},
  number={1},
  pages={1139},
  year={2019},
  publisher={Nature Publishing Group UK London}
}

@misc{aptos2019,
  title  = {Asia {P}acific  {T}ele-{O}phthalmology {S}ociety ({APTOS}) 2019 {B}lindness {D}etection {D}ataset},
  author = {APTOS},
  year   = {2019},
  note   = {\url{https://www.kaggle.com/c/aptos2019-blindness-detection}}
}

@article{srivastava2023artificial,
  title={Artificial intelligence and machine learning in ophthalmology: A review},
  author={Srivastava, Ojas and et.al.},
  journal={Indian Journal of Ophthalmology},
  volume={71},
  number={1},
  pages={11--17},
  year={2023},
  publisher={Medknow}
}

\end{document}